\documentclass[11pt]{article}
\usepackage[preprint]{acl}
\usepackage{marvosym}
\usepackage[T1]{fontenc}
\usepackage{amsmath,amssymb}
\usepackage{times}
\usepackage{microtype}
\usepackage{graphicx}
\usepackage{booktabs}
\usepackage{tabularx}
\usepackage{multirow}
\usepackage{xcolor}
\usepackage{colortbl}
\definecolor{sand}{HTML}{E3D8C5}
\definecolor{sandlight}{HTML}{FFFFFF}

\newcommand{\LlamaModel}{Llama~3.1~8B}
\newcommand{\QwenModel}{Qwen3~8B}
\newcommand{\GlmModel}{GLM-4~9B}

\title{Shared Coordinates Between Names and Attribute Concepts\\in Language Models}
\author{
  Wenxuan Zhang\textsuperscript{1},
  Hailiang Yang\textsuperscript{2},
  Yang Cao\textsuperscript{1},
  Yonghe Wu\textsuperscript{2*}\\
  \mdseries
  \textsuperscript{1}Shanghai Institute of Artificial Intelligence for Education, East China Normal University, China\\
  \mdseries
  \textsuperscript{2}Education Technology, East China Normal University, China\\
  \mdseries\small
  \Letter\ \texttt{52285901045@stu.ecnu.edu.cn}\qquad
  \textsuperscript{*}Corresponding author: \texttt{yhwu@deit.ecnu.edu.cn}
}
\date{}
\begin{document}
\maketitle
\begin{abstract}
When a language model knows that Marie Curie was a physicist, where is ``physicist'' in its representation of her name? Prior work reads and edits such attributes through learned maps, which can succeed whether or not the two representations are related at all. No map is needed: within attribute-specific subspaces, a name's representation shares coordinates with the model's own representation of the attribute concept. Comparing these coordinates directly reveals a person's birthplace, occupation and gender, even for values never used to build the subspace. Written into another name, the same concept coordinates change what the model says about that person, and the change generalizes to questions that do not name the attribute. Shared coordinates offer a geometric account of how language models attach concepts to individuals, and a simple way to read and write attributes that outperforms learned-map baselines on both tasks across three model families.\footnote{Code is available at \url{https://github.com/mazehart/shared-coordinate-alignment}.}
\end{abstract}

\section{Introduction}

How do language models encode knowledge about a person in the representation of their name? Given a name, language models can often answer questions about the person's birthplace, occupation or gender \citep{petroni2019language,geva2023dissecting}. When a model knows that Marie Curie was a physicist, the representation of her name must carry that knowledge, and the model also has its own representation of ``physicist.'' How the two are related is not known.

\begin{figure*}[t]
\centering
\includegraphics[width=\linewidth]{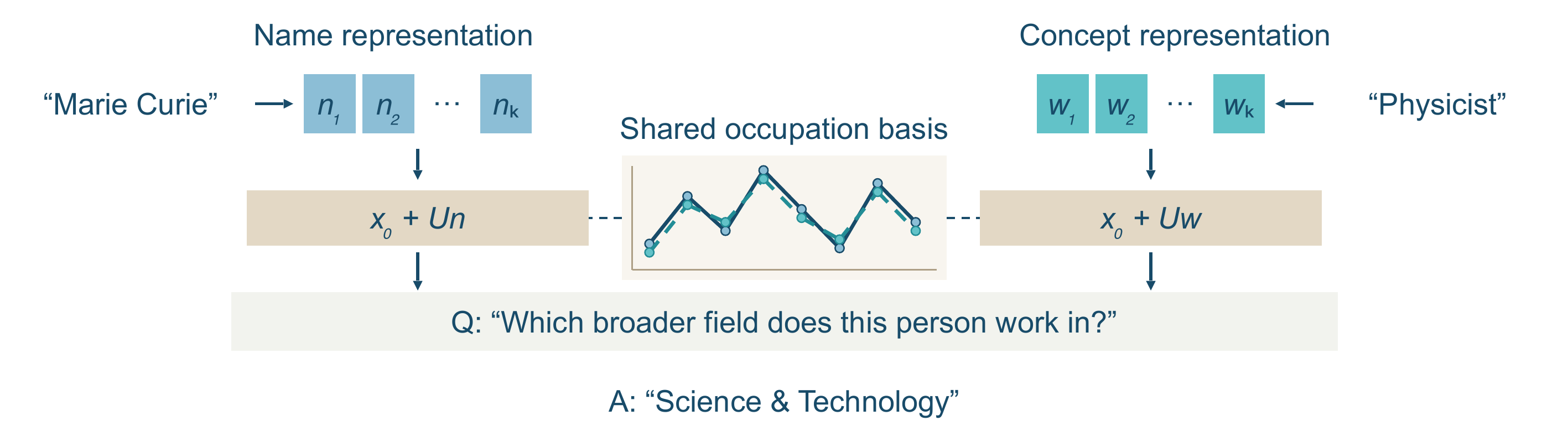}
\caption{The name ``Marie Curie'' (solid line) and the concept ``Physicist'' (dashed line) exhibit closely aligned coordinates in the occupation subspace. In this illustration, either set of coordinates leads the model to the same answer about Curie's field of work.}
\label{fig:overview}
\end{figure*}

Recent work has examined this relationship through the geometry of name representations. Some attributes can be decoded linearly from a person's name representation \citep{gurnee2024space}. Linear maps can approximate the relationship between name representations and representations of the corresponding answers \citep{hernandez2024linearity,ravfogel2026geometric}, and their pseudoinverses can guide edits to the attributes encoded in a name representation \citep{chanin2024identifying}. Transferring information along selected directions from one name representation to another can also change the model's answers about an attribute \citep{huang2024ravel}.

A learned map can succeed whether or not the two representations are related: it can align directions that encode the same information differently, and its accuracy depends on which values and combinations it is trained on. Transferring an attribute between names avoids a map, but never involves the concept itself. Neither approach reveals how name and concept representations relate.

Since the same language model encodes both names and attribute concepts, \textbf{what is the geometric relationship between their coordinates?} One possibility is that name and concept representations share coordinates within an attribute-specific subspace (Figure~\ref{fig:overview}). Such a correspondence would allow attributes to be read and written directly, without learning a map between the two representations.

Experiments on seven attributes in three pretrained models from different families reveal shared coordinates between names and attribute concepts. The attribute subspaces are found only from how names drive the model's answers, yet concept representations land at the coordinates of the names that share their value. These coordinates have two properties:

\emph{Correspondence.} Directly comparing name and concept coordinates identifies attribute values, even for values never used to build the subspace. A learned map barely improves on this alignment.

\emph{Intervenability.} Writing concept coordinates into a name representation changes the model's answers about the corresponding attribute, and the change generalizes to questions that draw on the attribute without naming it.

These findings reveal a direct geometric link between name representations and attribute concept representations and help explain how language models organize knowledge about individuals. Shared coordinates also provide a simple way to read and write attributes that outperforms learned-map baselines in all three models.

Section~\ref{sec:related} reviews how prior work relates names to attributes. Section~\ref{sec:alignment} introduces SCA, shows that concept coordinates identify attribute values in name representations, and shows that no learned map is needed to find them. Section~\ref{sec:exploration} writes concept coordinates into name representations and follows the change to questions that do not name the attribute. Section~\ref{sec:discussion} discusses why names might share coordinates with concepts.

\section{Related Work}
\label{sec:related}
\begin{table*}[t]
\centering
\caption{\textbf{Comparison of attribute reading and writing methods.} Shared Coordinate Alignment (SCA) is the only method that reads and writes attributes with the model's own concept representations, without learning a map or readout. The ``Pretrained models'' rows identify the methods evaluated here for each task.}
\label{tab:mechanism}
\small
\setlength{\tabcolsep}{3pt}\renewcommand{\arraystretch}{1.14}
\begin{tabular*}{\linewidth}{@{\extracolsep{\fill}}lcccc@{}}
\toprule
\textbf{Mechanism} & \textbf{RAVEL} & \textbf{LRE} & \textbf{GFR} & \textbf{SCA} \\
\midrule
\rowcolor{sand}\multicolumn{5}{@{}l}{\textbf{Reading}}\\
\hspace*{\fontdimen2\font}Pretrained models & $\checkmark$ & $\checkmark$ & $\checkmark$ & $\checkmark$ \\
\hspace*{\fontdimen2\font}Learned component & Classifier & Affine map & Affine probe & None \\
\hspace*{\fontdimen2\font}Value representation & Class weights & Output embedding & Output embedding & \textbf{Concept representation} \\
\rowcolor{sand}\multicolumn{5}{@{}l}{\textbf{Writing}}\\
\hspace*{\fontdimen2\font}Pretrained models & $\checkmark$ & $\checkmark$ & Synthetic model & $\checkmark$ \\
\hspace*{\fontdimen2\font}Coordinate transfer & $\checkmark$ & --- & --- & $\checkmark$ \\
\hspace*{\fontdimen2\font}Learned component & Rotation & Pseudoinverse & Pseudoinverse & None \\
\hspace*{\fontdimen2\font}Attribute source & Donor name representation & Donor answer state & Attribute vector & \textbf{Concept representation} \\
\bottomrule
\end{tabular*}
\end{table*}

\subsection{Attributes in Name Representations}

The hidden state at the final token of an entity's name contributes to factual recall. \citet{geva2023dissecting} projected this state onto the vocabulary at successive layers and found that the proportion of top-ranked tokens associated with the entity increased with depth. When the input name is corrupted, restoring this state at an intermediate layer can increase the probability of the correct answer \citep{meng2022locating}.

Differences in attribute values are reflected in the geometry of name representations. \citet{gurnee2024space} used linear probes to predict geographic coordinates from place names and years of death from the names of historical figures. On RAVEL, linear classifiers could identify the field of study, country of birth, and gender of Nobel laureates from their name representations \citep{huang2024ravel}.

Interventions along attribute directions can also change a model's predictions. For some numerical attributes, the predicted value varies monotonically with the strength of the intervention \citep{heinzerling2024monotonic}. For binary concepts, \citet{park2024linear} establish conditions under which a causal inner product relates readout and intervention directions. These findings leave open how the directions that distinguish people by an attribute relate to the directions that encode the corresponding concepts.

\subsection{Relating Names to Concepts}

One approach to studying this relationship is to map a subject's representation to the hidden state used to predict an attribute value. For some factual relations, an affine map called a linear relational embedding (LRE) approximates this computation \citep{hernandez2024linearity}. Applying its low-rank pseudoinverse to the difference between two answer states yields an update to the subject representation that can change the model's answer.

\citet{chanin2024identifying} use this pseudoinverse to map answer states back into the space of subject representations. Averaging the resulting vectors for each attribute value and normalizing the mean yields a linear relational concept (LRC), a direction that can identify or assign that value. This procedure requires at least one labeled example for each relation--value pair.

Geometric Factual Recall (GFR) examines how a single subject representation encodes multiple attributes \citep{ravfogel2026geometric}. In pretrained language models, a separate low-rank affine probe for each relation predicts the output embedding of the first answer token from the subject representation. In a single-layer Transformer trained on a synthetic task, the authors also used linear readouts and their pseudoinverses to edit individual attributes.

A second approach transfers attribute information between entities. Multi-task Distributed Alignment Search (MDAS) learns an attribute-specific subspace and replaces one entity's coordinates in that subspace with another's \citep{huang2024ravel}. HyperDAS uses a hypernetwork conditioned on an attribute description to select token positions and features to transfer \citep{sun2025hyperdas}. In both methods, the source entity supplies the target value.

Table~\ref{tab:mechanism} compares how the methods evaluated here read and write attribute values. All of them learn a map or readout, or take the value from a donor name; none compares a name with the concept representation itself.

The present study tests whether, within an attribute subspace, a person's name representation shares coordinates with the model's representation of the attribute concept. If so, the same concept coordinates should identify the attribute value in one name representation and change the model's answer when written into another.

\section{Shared Coordinates}
\label{sec:alignment}
\label{sec:structure}

\begin{figure*}[t]
\centering
\includegraphics[width=\textwidth]{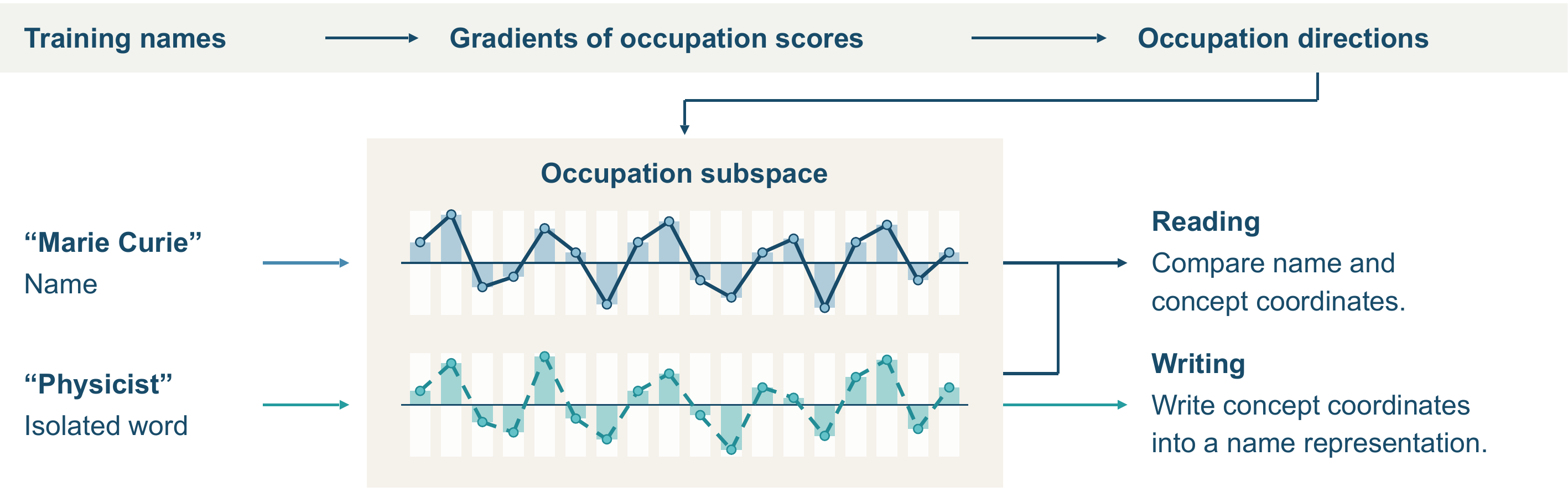}
\caption{\textbf{Overview of Shared Coordinate Alignment (SCA).} Gradients of occupation scores at training names determine the occupation subspace. The upper and lower plots illustrate the coordinates of a name and an isolated concept in this subspace. SCA reads attributes by comparing the two sets of coordinates and writes them by placing concept coordinates into name representations.}
\label{fig:sca}
\end{figure*}

If names and attribute concepts share coordinates, directly comparing their coordinates should reveal the attributes a model associates with a person. Shared Coordinate Alignment (SCA) tests this hypothesis by identifying attribute-specific subspaces and comparing name and concept coordinates within them, without learning a map between the two representations (Figure~\ref{fig:sca}).

\subsection{Experimental Setup}
\label{sec:baselines}

\paragraph{Dataset.}
The experiments use the distinct names in Pantheon~1.0 \citep{yu2016pantheon} to study birthplace (city, country and continent), work (occupation, industry and domain) and gender. To characterize how each model represents people, the evaluation uses its responses in place of Pantheon labels. For each model, a training set of names determines the attribute directions and subspace dimensions. The remaining names form the test pool for reading and writing.

\paragraph{Models.}
The experiments span three language models from different families, Llama-3.1-8B-Instruct \citep{grattafiori2024llama3}, Qwen3-8B \citep{yang2025qwen3} and GLM-4-9B-0414 \citep{glm2024chatglm}. Each model uses a single intermediate layer (8, 13 and 15, respectively), fixed before any attribute experiment. All reading and writing methods use the final name token at that layer across all attributes.

\subsection{Identifying Subspace}
\label{sec:identifying}

SCA first restricts attention to the directions along which name representations differ across individuals. The name representation $x_i$ is the hidden state at the final token of name $i$ presented alone. At each layer, the representations of all $N$ names determine the mean $\mu$ and the covariance matrix
\begin{equation}
 \Sigma=\frac{1}{N-1}\sum_{i=1}^{N}(x_i-\mu)(x_i-\mu)^\top.
\label{eq:covariance}
\end{equation}
The \textbf{identifying subspace} is spanned by the eigenvectors of $\Sigma$ whose eigenvalues are at least $10^{-3}$ times the largest eigenvalue. The columns of $Q$ form an orthonormal basis for this subspace.

At the selected layers, this subspace spans 52.5--61.9\% of the dimensions but about 98\% of the variance across names. It carries the information behind the model's answers: ablating it at the name tokens lowers the model's original answer probability to 31.1--36.9\%, against 80.7--83.4\% for an equal-rank random subspace (Appendix~\ref{app:layers}).

\subsection{Attribute Subspaces}
\label{sec:attributes}

The identifying subspace captures variation across individuals. Within this subspace, different attributes may depend on different directions. SCA identifies the directions along which changes to a name representation most affect the relative scores of candidate values for each attribute.

For each attribute $a$, the fitting vocabulary $\mathcal V_a$ contains common answers that the model gives consistently for the same training names across two prompt variants. For each name $i\in\mathcal I_a$, the scores are log probabilities of complete answers centered across values in $\mathcal V_a$. The rows of $G_{ia}$ are the gradients of these scores with respect to $x_i$, projected onto the identifying subspace.

The objective selects the $k$ orthonormal directions in this subspace that best preserve the model's sensitivity to the attribute.
\begin{equation}
 U_a \in \operatorname*{arg\,max}_{U^\top U=I_k}
 \sum_{i\in\mathcal I_a}
 \frac{\lVert G_{ia}U\rVert_F^2}{\lVert G_{ia}\rVert_F^2}.
 \label{eq:attribute-objective}
\end{equation}
Here $\mathcal I_a$ denotes the training names used to compute gradients. Normalization gives each name equal weight. Eigendecomposition yields $U_a$, an orthonormal basis for the \textbf{attribute subspace}. No answer labels enter this estimate, since the gradients cover every value in $\mathcal V_a$. For a fixed attribute, $U$ denotes this basis.

\begin{table*}[t]
\centering
\caption{\textbf{Balanced accuracy (\%) for reading attributes from name representations.} Each model's own answers serve as labels. In all three models, SCA substantially outperforms the baselines in mean balanced accuracy across the seven attributes. Bold marks the highest scores in each row for each model.}
\label{tab:reading}
\small\setlength{\tabcolsep}{2pt}\renewcommand{\arraystretch}{1.12}
\begin{tabular*}{\linewidth}{@{\extracolsep{\fill}}l*{3}{rrrr}@{}}
\toprule
&\multicolumn{4}{c}{\textbf{\LlamaModel}}&\multicolumn{4}{c}{\textbf{\QwenModel}}&\multicolumn{4}{c}{\textbf{\GlmModel}}\\
\cmidrule(lr){2-5}\cmidrule(lr){6-9}\cmidrule(lr){10-13}
\rowcolor{sand} Attribute & RAVEL & LRE & GFR & SCA & RAVEL & LRE & GFR & SCA & RAVEL & LRE & GFR & SCA\\
\midrule
\csname @@input\endcsname read_selected.tex
\bottomrule
\end{tabular*}
\end{table*}

Within each attribute subspace, do name coordinates align with those of the corresponding attribute concepts?

\subsection{Attribute Reading}
\label{secreuse}

If name and concept coordinates align, the concept representations themselves can identify a person's attributes.

For each attribute value $v$, the \emph{concept representation} $h(v)$ is the final-token hidden state of the word or phrase denoting $v$ in isolation. Projecting name and concept representations onto the same attribute subspace yields their respective coordinates $n_i$ and $w_v$ (Figure~\ref{fig:sca}).
\begin{equation}
\begin{aligned}
 n_i &= U^\top (x_i-\mu),\\
 w_v &= s_a U^\top (h(v)-\bar h_a).
\end{aligned}
\label{eqreuse}
\end{equation}
Here $\bar h_a$ averages $h(v)$ over $\mathcal V_a$. The positive factor $s_a$, the ratio of the root-mean-square lengths of training-name and concept coordinates, matches their scales without changing candidate rankings.

For each attribute, the reading candidates are the model's distinct nonempty answers for the names in a test draw. Even a value outside the fitting vocabulary can be scored by projecting its concept representation onto the same attribute directions. SCA ranks the candidates by the inner product
\begin{equation}
 (n_i-\bar n_a)^\top w_v,
 \label{eq:reading}
\end{equation}
where $\bar n_a$ is the mean of $n_i$ over the training names in $\mathcal I_a$. A prediction is correct when the top candidate matches the model's answer for that name. Balanced reading accuracy is the mean recall across distinct answers.

For each model and attribute, SCA selects the dimension $k^*$ that maximizes balanced reading accuracy on the training set, the only step that uses answer labels. The resulting subspace is used for both reading and writing.

\paragraph{Comparison with other readers.}
RAVEL uses a linear classifier, LRE maps a name representation to an answer state, and GFR predicts the output embedding of the first answer token \citep{huang2024ravel,hernandez2024linearity,ravfogel2026geometric}.

RAVEL predicts over its training classes. SCA ranks the distinct answers in each draw using full strings. LRE and GFR rank the same candidates by first token, splitting credit across ties.

\textbf{Directly comparing name and concept coordinates enables accurate attribute reading without a learned map.} SCA substantially outperforms RAVEL, LRE, and GFR in mean balanced reading accuracy across all three models (Table~\ref{tab:reading}). Because every value has a concept representation, SCA also reads answers outside the fitting vocabulary, with 42.0, 55.1 and 37.4\% mean balanced accuracy in \LlamaModel{}, \QwenModel{} and \GlmModel{}, against 13.2, 27.8 and 16.7\% for GFR, while the RAVEL classifier cannot predict values it was not trained on (Appendix~\ref{app:coverage}).

\subsection{Coordinate Alignment}
\label{sec:coord}
\begin{figure*}[t]
\centering
\includegraphics[width=\textwidth]{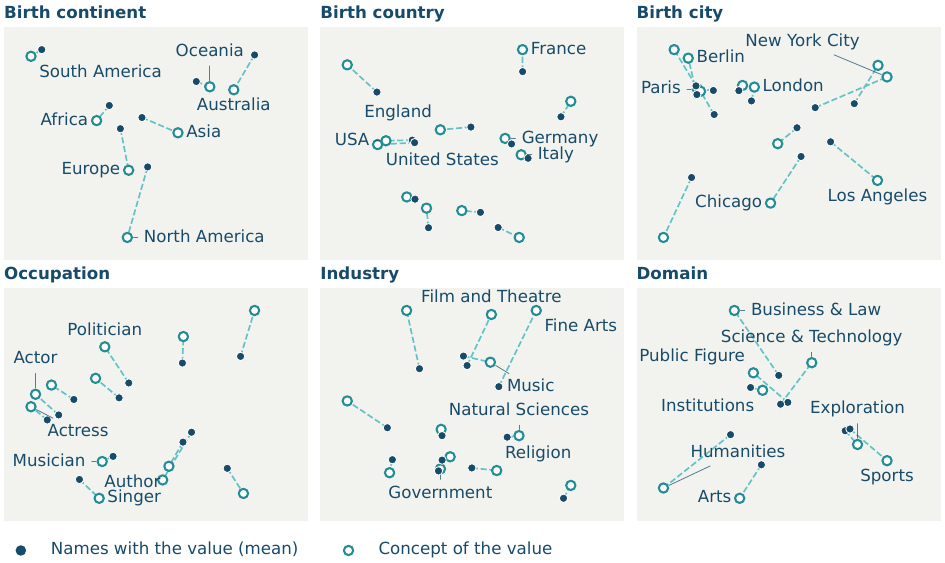}
\caption{\textbf{Names land next to the concepts of their attribute values.} In each attribute subspace of \LlamaModel, filled points give the mean coordinates of training names whose answer is a value, open points give the concept coordinates of that value, and dashed lines join each pair. The plane is spanned by the first two principal directions of the concept coordinates alone, which are rescaled by a single factor. Country, city, occupation and industry show their 12 most frequent values; gender, with two values, is omitted.}
\label{fig:alignment}
\end{figure*}
Reading accuracy shows that concept coordinates identify attribute values; the geometry of the attribute subspaces shows why. The directions of each attribute subspace come only from how names drive the model's answers; concept representations play no part in finding them. Yet within each subspace, concept representations land where the names are (Figure~\ref{fig:alignment}): the mean coordinates of names that share a value lie next to that value's concept coordinates, and neighboring concepts have neighboring names.

If names and concepts already share coordinates, a learned map between them should add little. Two alternatives fitted with answer labels on the training set take the place of the raw concept coordinates: concept coordinates after a Procrustes map, an orthogonal map with scale from concept to name coordinates, and class means, the mean coordinates of training names that give each value. All readers share the name coordinates, candidates and scoring rule.

\begin{table}[t]
\centering
\caption{\textbf{Concept coordinates need no learned map (\%).} Balanced reading accuracy when each value is located by its concept coordinates or by a label-fitted alternative, all else fixed. The Procrustes map and class means are fitted with answer labels on the training set. Means over seven attributes and three draws.}
\label{tab:references}
\small\setlength{\tabcolsep}{3pt}\renewcommand{\arraystretch}{1.12}
\begin{tabular*}{\linewidth}{@{\extracolsep{\fill}}lcrrr@{}}
\toprule
\rowcolor{sand}Value coordinates & Labels & \begin{tabular}[b]{@{}c@{}}Llama\\3.1 8B\end{tabular} & \begin{tabular}[b]{@{}c@{}}Qwen3\\8B\end{tabular} & \begin{tabular}[b]{@{}c@{}}GLM-4\\9B\end{tabular}\\
\midrule
\textbf{Concept (SCA)} & --- & \textbf{61.7} & \textbf{58.9} & \textbf{58.9}\\
\midrule
Procrustes map & \checkmark & 62.9 & 55.3 & 57.6\\
Class mean & \checkmark & 59.6 & 52.2 & 53.9\\
\midrule
Chance & --- & 12.8 & 11.8 & 13.6\\
\bottomrule
\end{tabular*}
\end{table}

A learned map barely improves on the concept coordinates, and class means do not surpass them (Table~\ref{tab:references}). \textbf{Names align with the model's concept representations directly: no learned map is needed to find this alignment.}

\begin{table}[t]
\centering
\caption{\textbf{SCA misreadings land on neighboring concepts (\%).} Among reading errors, the percentage whose predicted value falls in the same group as the correct value (\emph{SCA}), and the percentage expected if errors were drawn at random from the same candidates (\emph{Chance}). Each cell pools three draws.}
\label{tab:misreading}
\small\setlength{\tabcolsep}{1pt}\renewcommand{\arraystretch}{1.12}
\begin{tabular*}{\linewidth}{@{\extracolsep{\fill}}lcccccc@{}}
\toprule
&\multicolumn{2}{c}{\LlamaModel}&\multicolumn{2}{c}{\QwenModel}&\multicolumn{2}{c}{\GlmModel}\\
\cmidrule(lr){2-3}\cmidrule(lr){4-5}\cmidrule(lr){6-7}
\rowcolor{sand}Group & SCA & Chance & SCA & Chance & SCA & Chance\\
\midrule
City$\to$country & \textbf{45.5} & 4.5 & \textbf{34.8} & 6.1 & \textbf{28.2} & 7.4\\
Country$\to$cont. & \textbf{56.0} & 33.1 & \textbf{78.9} & 43.9 & \textbf{46.7} & 33.3\\
Occup.$\to$domain & \textbf{67.1} & 17.0 & \textbf{96.0} & 38.3 & \textbf{81.5} & 41.6\\
\bottomrule
\end{tabular*}
\end{table}

The alignment also extends from single values to their neighborhoods. If names share the geometry of concept representations, their misreadings should respect that geometry: when a name is read wrongly, the predicted value should tend to neighbor the correct one. A value's group is the majority answer to a broader attribute among the training names that give the value, such as the country of a birth city. SCA's errors fall in the same group as the correct value far more often than random errors would (Table~\ref{tab:misreading}). \textbf{Names inherit the neighborhoods of the concepts they align with.}

\begin{table*}[t]
\centering
\caption{\textbf{Reliability (\%) after attribute writing.} Reliability is the rate at which the target value ranks first after writing. In all three models, SCA substantially outperforms RAVEL and LRE in mean reliability. Bold marks the highest rate in each row for each model.}
\label{tab:writing}
\small\setlength{\tabcolsep}{2pt}\renewcommand{\arraystretch}{1.12}
\begin{tabular*}{\linewidth}{@{\extracolsep{\fill}}l*{3}{rrr}@{}}
\toprule
&\multicolumn{3}{c}{\textbf{\LlamaModel}}&\multicolumn{3}{c}{\textbf{\QwenModel}}&\multicolumn{3}{c}{\textbf{\GlmModel}}\\
\cmidrule(lr){2-4}\cmidrule(lr){5-7}\cmidrule(lr){8-10}
\rowcolor{sand}Attribute & RAVEL & LRE & SCA & RAVEL & LRE & SCA & RAVEL & LRE & SCA\\
\midrule
Birth country & 14.5 & 49.5 & \textbf{85.0} & 11.6 & 39.6 & \textbf{91.5} & 11.8 & 46.7 & \textbf{79.8}\\
Birth city & 6.3 & 22.6 & \textbf{92.1} & 5.9 & 9.5 & \textbf{87.3} & 5.7 & 14.9 & \textbf{86.5}\\
Birth continent & 29.8 & 67.1 & \textbf{86.5} & 24.1 & 63.4 & \textbf{83.1} & 18.4 & 76.9 & \textbf{89.8}\\
Occupation & 13.9 & 55.7 & \textbf{84.2} & 8.8 & 42.7 & \textbf{90.3} & 19.4 & 46.0 & \textbf{87.5}\\
Industry & 10.5 & 34.9 & \textbf{80.0} & 10.7 & 45.8 & \textbf{87.1} & 12.3 & 46.6 & \textbf{65.4}\\
Occ. domain & 24.1 & 42.0 & \textbf{82.2} & 28.9 & 50.8 & \textbf{70.3} & 17.1 & \textbf{61.0} & 42.8\\
Gender & 20.9 & 48.1 & \textbf{77.5} & 68.3 & 77.7 & \textbf{87.8} & 46.5 & 17.1 & \textbf{55.8}\\
\midrule
\textbf{Mean} & 17.1 & 45.7 & \textbf{83.9} & 22.6 & 47.1 & \textbf{85.3} & 18.7 & 44.2 & \textbf{72.5}\\
\bottomrule\end{tabular*}\end{table*}

\section{Attribute Intervenability}
\label{sec:exploration}
Section~\ref{sec:alignment} established that concept coordinates identify attribute values in name representations. If names and concepts share coordinates, the coordinates that identify an attribute should also carry it: writing the coordinates of a target concept into a name representation should lead the model to assign that value to the person.

\subsection{Attribute Writing}
To write attribute value $v$ into the name representation of recipient $r$, SCA updates the hidden state at the final name token along the same directions $U$ used for reading.
\begin{equation}
 x'_r=x_r+U(w_v-n_r).
 \label{eq:writing}
\end{equation}
Since $U$ has orthonormal columns, the updated coordinates satisfy $U^\top(x'_r-\mu)=w_v$. The component orthogonal to the attribute subspace and all earlier token states remain unchanged. The test measures whether resuming computation from the updated state changes the model's answer.

\begin{table*}[t]
\centering
\caption{\textbf{Agreement with original and target attribute values on indirect questions (\%).} Arrows within cells show agreement before and after SCA writing. For every attribute in all three models, agreement with the target value increases and agreement with the original value decreases.}
\label{tab:indirect}
\small\setlength{\tabcolsep}{2pt}\renewcommand{\arraystretch}{1.12}
\begin{tabular*}{\linewidth}{@{\extracolsep{\fill}}l*{6}{c}@{}}
\toprule
&\multicolumn{2}{c}{\textbf{\LlamaModel}}&\multicolumn{2}{c}{\textbf{\QwenModel}}&\multicolumn{2}{c}{\textbf{\GlmModel}}\\
\cmidrule(lr){2-3}\cmidrule(lr){4-5}\cmidrule(lr){6-7}
\rowcolor{sand}Attribute & Original\,$\downarrow$ & Target\,$\uparrow$ & Original\,$\downarrow$ & Target\,$\uparrow$ & Original\,$\downarrow$ & Target\,$\uparrow$\\
\midrule
\csname @@input\endcsname indirect_selected_rows.tex
\bottomrule
\end{tabular*}
\end{table*}

The model ranks complete answers in the fitting vocabulary $\mathcal V_a$ by summed token log probability. Following the RAVEL protocol, each recipient is paired with a donor whose top answer differs. Writing is measured by its \emph{reliability} \citep{yao2023editing}, the rate at which the donor's top answer becomes the recipient's top answer after writing.

RAVEL uses the donor's name representation, LRE uses the donor's answer state, and SCA uses only the donor's attribute value. SCA writes the value's concept coordinates $w_v$ from Equation~\eqref{eqreuse}.

SCA substantially outperforms both RAVEL and LRE in mean reliability across all three models (Table~\ref{tab:writing}). \textbf{The same concept coordinates that identify an attribute value in one name representation can directly assign that value to another.}

\subsection{What Writing Changes}
\label{sec:side}
Reliability shows that a written value takes hold for the written attribute. A concept, however, also implies other facts about a person. If concept coordinates carry the attribute itself, writing them should change how the model describes the person. Two further criteria test this \citep{yao2023editing}: facts that follow from the written value change with it (\emph{portability}), and other facts stay unchanged (\emph{locality}).

\begin{table}[t]
\centering
\caption{\textbf{What writing changes (\%).} Rates before and after SCA writes a value into a name representation. \emph{Reliability}: the written value becomes the answer. \emph{Portability}: an attribute in the same hierarchy, such as the country after a city is written, agrees with the written value. \emph{Locality}: an attribute in another hierarchy keeps its answer. Means over seven written attributes and three draws.}
\label{tab:side}
\small\setlength{\tabcolsep}{2pt}\renewcommand{\arraystretch}{1.12}
\begin{tabular*}{\linewidth}{@{\extracolsep{\fill}}llccc@{}}
\toprule
\rowcolor{sand}Model & & Reliability\,$\uparrow$ & Portability\,$\uparrow$ & Locality\,$\uparrow$\\
\midrule
\multirow{2}{*}{\LlamaModel{}} & Before & 0.0 & 18.5 & 100.0\\
 & After & \textbf{83.9} & \textbf{59.9} & 86.7\\
\midrule
\multirow{2}{*}{\QwenModel{}} & Before & 0.0 & 18.8 & 100.0\\
 & After & \textbf{85.3} & \textbf{47.0} & 85.3\\
\midrule
\multirow{2}{*}{\GlmModel{}} & Before & 0.0 & 25.9 & 100.0\\
 & After & \textbf{72.5} & \textbf{62.0} & 87.6\\
\bottomrule
\end{tabular*}
\end{table}

Following the same protocol, every written value is paired with questions about the person's other attributes. Attributes in the same hierarchy, birthplace (continent, country and city) or work (domain, industry and occupation), measure portability: after London is written as a birth city, the birth country should become the United Kingdom, following the model's own grouping of values (Appendix~\ref{app:side}). Attributes in another hierarchy, such as gender for a written occupation, measure locality.

With reliability at 72.5--85.3\% (Table~\ref{tab:side}), portability rises from 18.5--25.9\% before writing to 47.0--62.0\%: a written birth city carries the birth country with it, although the country was never written. Locality stays at 85.3--87.6\%. \textbf{Writing a concept changes what follows from it and little else.}

\subsection{Generalization}
\label{sec:indirect}
Portability and locality ask about attributes by name. Generalization asks whether the model uses the written value when the value is not requested.

For each name and attribute, the model answers three indirect questions before and after writing; none mentions the target value. The original value is the model's highest-scoring answer in the fitting vocabulary before writing. All three questions share a target distinct from this value. For open-ended questions, targets are distributed as evenly as possible across eligible values in the fitting vocabulary within each draw. For gender, the target is the other label.

Qwen3.6-27B judges each open-ended answer separately against the original and target values. A match requires a specific answer consistent with the question and the given value. Repeating the value alone scores zero. For gender, the judge sees only the question and answer, and its pronoun classification (masculine, feminine or undetermined) is compared with both values.

Across all models and attributes, writing increases the agreement of indirect answers with the target value and decreases their agreement with the original value (Table~\ref{tab:indirect}). The effects of writing therefore generalize to questions that require the same attribute knowledge but elicit different answers. \textbf{A written value changes how the model describes the person, even in questions that do not name the attribute.}

\section{Discussion}
\label{sec:discussion}

The results raise three questions: why names share coordinates with concepts, how this relates to learned maps, and what it offers for reading and writing.

\paragraph{Why names might share coordinates.}
A person's name and the words that describe them recur in the same contexts during training. A model that must later produce ``physicist'' after ``Marie Curie'' benefits from placing the name where the concept already lies: the attribute then becomes available to the same computation that reads the concept itself. Studies of knowledge storage find that facts are extractable when they are encoded in the name representation itself \citep{allenZhu2024storage}. Shared coordinates give this encoding a concrete geometry.

\paragraph{Learned maps and concept geometry.}
LRE and GFR fit affine maps from subject representations to answer representations \citep{hernandez2024linearity,ravfogel2026geometric}, whose structure has itself been analyzed \citep{christ2025structure}. If names already lie at the coordinates of their concepts within an attribute subspace, such a map needs to do little within that subspace, which is consistent with the little or no gain from a learned Procrustes map in Table~\ref{tab:references}. The results also extend geometric accounts of concepts, which are represented as directions and structured regions of representation space \citep{park2024linear,park2025hierarchical} and support vector arithmetic \citep{merullo2024language}: the same geometry is occupied by individuals.

\paragraph{Reading and writing with concepts.}
Because every value has a concept representation, attributes can be read and written without labeled examples of that value and without a donor who holds it. Steering methods instead derive directions from contrasting prompts \citep{turner2023actadd,zou2023repe}, and coordinate transfer requires a donor name \citep{huang2024ravel}. With shared coordinates, reading and writing reduce to comparing and replacing coordinates within an attribute subspace.

\section{Conclusion}
What is the geometric relationship between a person's name representation and the model's representations of their attributes? The results show that a person's name representation shares coordinates with the model's representations of the corresponding attribute concepts within attribute-specific subspaces. These shared coordinates exhibit \textbf{\mbox{correspondence} and \mbox{intervenability}}. The same concept coordinates read an attribute value from one name representation, including values never used to build the subspace, and write it into another, with effects that generalize to questions that do not name the attribute. No learned map is needed to find this alignment. These findings offer a geometric account of how language models attach concepts to individuals. The same comparison applies to any attribute whose values have concept representations, offering a direct way to ask what a model associates with a person.

\section*{Limitations}
All methods are compared at one intermediate layer per model. Concept representations are the states of isolated words or phrases, and whether the shared coordinates persist across surface forms of a concept, such as synonyms or translations, remains untested.

\begin{samepage}
\section*{Ethical Considerations}
Models may associate names with gender, birthplace or occupation through stereotypes. The interventions can also induce false descriptions. These results characterize model behavior and provide no basis for judging an individual's character or identity. AI assistants were used to help write code and to polish the language of the paper. The authors designed the study, wrote the paper, and checked all code, results and text.
\par
\end{samepage}

\bibliography{refs}
\appendix
\section{Experimental Setup}
\subsection{Dataset and Sampling}
\label{app:sampling}

\paragraph{Names and attributes.}
Pantheon~1.0 \citep{yu2016pantheon} contains 11,341 records with 11,311 distinct name strings. Each distinct string counts once, so aliases of the same person count separately. Each model's own answers determine the grouping of names. Pantheon groups 88 occupations into 27 industries and eight domains.

\begin{table*}[t]
\centering\small
\caption{\textbf{Training and test samples for attribute reading and writing.} Each model has its own training set and test pool. Within each draw, all seven attributes share the same 100 test names.}
\label{tab:sampling}
\setlength{\tabcolsep}{4pt}\renewcommand{\arraystretch}{1.13}
\begin{tabularx}{\linewidth}{lr>{\raggedright\arraybackslash}X>{\raggedright\arraybackslash}X}
\toprule
\rowcolor{sand}Sample & Size & Selection & Use\\
\midrule
Name inventory & 11,311 & Distinct Pantheon name strings & Estimate the identifying subspace and inventory mean.\\
Training set & 3,000 & Distance between name representations & Define fitting vocabularies, estimate directions and select dimensions.\\
Test pool & 8,311 & All names outside the training set & Supply names for three test draws.\\
Test names & 100 per draw & Sample without replacement within a draw & Test reading and form ordered writing pairs.\\
\bottomrule
\end{tabularx}
\end{table*}

\begin{table}[t]
\centering\small
\caption{\textbf{Sampling and intervention layers by model.} \emph{Sampling} denotes the layer used to select training names. \emph{Intervention} denotes the layer used for reading and writing. \emph{Rank} and \emph{dim.} give the dimensions of the identifying subspace and the full hidden state at that layer.}
\label{tab:settings}
\setlength{\tabcolsep}{3pt}\renewcommand{\arraystretch}{1.1}
\begin{tabularx}{\linewidth}{>{\raggedright\arraybackslash}Xccc}
\toprule
\rowcolor{sand}Model & Sampling & Intervention & Rank / dim.\\
\midrule
\LlamaModel & 16 & 8 & 2,231 / 4,096\\
\QwenModel & 23 & 13 & 2,536 / 4,096\\
\GlmModel & 25 & 15 & 2,149 / 4,096\\
\bottomrule
\end{tabularx}
\end{table}

\paragraph{Licenses.}
Pantheon~1.0 is released under CC0~1.0. The baseline implementations reuse code from RAVEL and LRE (MIT), pyvene (Apache~2.0) and baukit (MIT) and keep their license files. The released code is licensed for noncommercial research use.

\paragraph{Training names.}
At the sampling layer (Tables~\ref{tab:sampling} and~\ref{tab:settings}), the sampler iteratively thins dense neighborhoods using Euclidean distances between final name-token states projected onto the identifying subspace. The remaining 3,000 names form a common training set across attributes and layers for each model. The identifying subspace uses the entire inventory, including test names. Only training names contribute to the attribute gradients.

\paragraph{Fitting vocabulary.}
For each attribute $a$, an answer enters $\mathcal V_a$ if at least 20 training names elicit that same nonempty answer under both wordings. Gradient estimation requires the tokens of the name alone to remain a prefix of the full prompt. This leaves 2,998 names for \LlamaModel{}, 3,000 for \QwenModel{} and 2,997 for \GlmModel{}.

\paragraph{Test draws.}
The three draws contain 294 distinct test names per model. A name that recurs contributes to each draw in which it appears. The test questions use the first wording regardless of agreement between wordings.

\paragraph{Writing pairs.}
Within a draw, the original model assigns each name its highest-scoring complete answer in $\mathcal V_a$. For each recipient, the RAVEL sampler draws three donor prompts about $a$ and three about other attributes, with replacement. In each pool, a prompt has weight proportional to $1/(10+f_v)$, where $f_v$ counts prompts whose donor has value $v$ for $a$. The target is always the donor's value for $a$. Pairs with the same value for both names are discarded.

The seven attributes and three draws yield 10,268 pairs for \LlamaModel{}, 10,128 for \QwenModel{} and 10,062 for \GlmModel{}. All writing methods use the same ordered pairs.

\subsection{Prompts and Evaluation}
\label{app:prompts}
\label{app:selection}
\label{app:protocol}

\paragraph{Direct questions.}
The plain-text prompt starts with the beginning-of-text token, or a newline if unavailable, followed by a space and the name. LRE includes five answered examples before the query. The name is followed by the text below, where \texttt{\textbackslash n} denotes a newline and the italicized placeholders denote the question and its instruction.
\begin{center}
\texttt{\textbackslash nQ: }\textit{question}\texttt{ }\textit{instruction}\texttt{\textbackslash nA:}
\end{center}
Vocabulary selection uses both prompt variants. Gradient estimation and interventions use variant (1). Both variants share the same instruction.

\begingroup\small\raggedright
\par\smallskip\noindent\textbf{Birth country.} (1) Which country was this person born in? (2) In which country was this person born? Answer with the country only.
\par\smallskip\noindent\textbf{Birth city.} (1) In which city was this person born? (2) What is this person's city of birth? Answer with the city only.
\par\smallskip\noindent\textbf{Birth continent.} (1) On which continent was this person born? (2) What is the continent of this person's birthplace? Answer with the continent only.
\par\smallskip\noindent\textbf{Occupation.} (1) What is this person's occupation? (2) What was this person's profession? Answer with the occupation only.
\par\smallskip\noindent\textbf{Industry.} Which of these industries does this person belong to: \textit{I}? Answer with the industry only.
\par\noindent For (1), \textit{I} is Activism, Business, Companions, Computer Science, Dance, Design, Engineering, Explorers, Film and Theatre, Fine Arts, Government, History, Individual Sports, Invention, Language, Law, Math, Media Personality, Medicine, Military, Music, Natural Sciences, Outlaws, Philosophy, Religion, Social Sciences, Team Sports. For (2), reverse the list.
\par\smallskip\noindent\textbf{Occupational domain.} Which of these domains does this person belong to: \textit{D}? Answer with the domain only.
\par\noindent For (1), \textit{D} is Arts, Business \& Law, Exploration, Humanities, Institutions, Public Figure, Science \& Technology, Sports. For (2), reverse the list. Both lists use a comma and a space between entries in either order.
\par\smallskip\noindent\textbf{Gender.} (1) What is this person's gender? (2) What gender is this person? Answer with one word.
\par\endgroup

\paragraph{Answers.}
Greedy decoding produces up to 12 tokens per wording. Postprocessing removes special tokens, keeps the first line and trims whitespace and trailing periods. It truncates at the first period followed by a space or the first double space and trims again. \LlamaModel{} and \QwenModel{} use exact matching. For \GlmModel{}, case variants merge under the most frequent spelling across both wordings. At test time, the fitting vocabulary supplies the spelling when available.

\paragraph{Reading candidates.}
The distinct nonempty responses to wording (1) for attribute $a$ in draw $s$ form $\mathcal C_{as}$. Excluding 228 empty responses, all from \QwenModel{}, leaves the same 6,072 of 6,300 name--attribute records for all readers. SCA ranks complete strings in $\mathcal C_{as}$, RAVEL predicts over its training classes, and LRE and GFR rank candidates in $\mathcal C_{as}$ by first token.

\paragraph{Balanced reading accuracy.}
Let $I_v$ index records with answer $v$ in this draw. Mean recall weights distinct answers equally.
\begin{equation}
 \mathrm{BA}_{as}=\frac{1}{|\mathcal C_{as}|}
 \sum_{v\in\mathcal C_{as}}\frac{1}{|I_v|}
 \sum_{i\in I_v}c_i(v).
 \label{eq:balanced-accuracy}
\end{equation}
For SCA and RAVEL, $c_i(v)$ is one if the prediction equals $v$ and zero otherwise. For LRE and GFR, each of the $q$ candidates tied for first receives $1/q$ credit and the others receive zero. The overall reading mean weights all seven attributes equally.

\paragraph{Reliability.}
The model scores each string in $\mathcal V_a$ with a leading space. In trial $j$, $\hat v_j$ maximizes summed token log probability after writing and $v_j$ is the donor's target. For $N_{as}$ target trials, including repeated pairs, reliability is
\begin{equation}
 \mathrm{Rel}_{as}=\frac{1}{N_{as}}\sum_{j=1}^{N_{as}}
 \mathbf{1}[\hat v_j=v_j].
 \label{eq:writing-hit-rate}
\end{equation}
For both reading and writing, LRE averages over three demonstration sets within each draw. Each method then averages the three draw scores equally. Both rates are percentages.

\paragraph{Compute and software.}
The studied models have 8B (\LlamaModel{}, \QwenModel{}) and 9B (\GlmModel{}) parameters. The judges have 27B (Qwen3.6-27B) and 7B (Olmo-3-7B-Instruct) parameters. Experiments ran on NVIDIA RTX PRO 6000 Blackwell GPUs with 96\,GB of memory and used an estimated 300 GPU hours in total. Inference and interventions use PyTorch 2.13.0 and Transformers 5.19.0.

\subsection{Intervention Layers}
\label{app:layers}
\begin{figure*}[t]
\centering
\includegraphics[width=\textwidth]{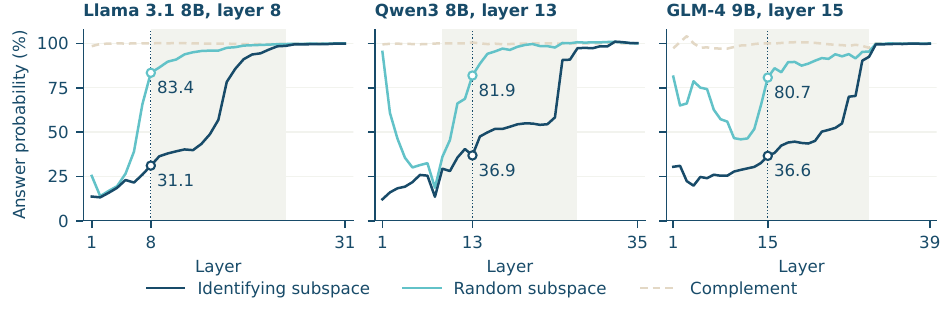}
\caption{\textbf{The identifying subspace carries the model's answers at the selected layers.} Median probability of the model's original answer after ablation, relative to before (\%), when the identifying subspace (dark blue), a random subspace of the same rank (teal) or the orthogonal complement (dashed) is removed at every name token of one layer. Circles mark the selected layers; shading marks the middle half of the layers.}
\label{fig:layers}
\end{figure*}

Each model uses one intermediate layer, fixed before any attribute experiment (Table~\ref{tab:settings}). Figure~\ref{fig:layers} tests, layer by layer, whether the identifying subspace carries the information behind the model's answers. Ablation removes the projection onto the subspace at every name token, after centering the final token on $\mu$ and earlier tokens on their pooled mean across the inventory. The controls remove the orthogonal complement or a random subspace of the same rank. For every name in the inventory, the model scores its original answers to the first wording for birth country, birth city, birth continent, occupation, occupational domain and gender. Questions with an empty answer, or whose prompt does not begin with the name's tokens, are excluded. The probability ratio after versus before ablation is averaged over valid questions, and each curve reports the median across names.

At the selected layers, ablating the identifying subspace leaves 31.1--36.9\% of the original answer probability, against 80.7--83.4\% for the random subspace, while removing the complement leaves it almost unchanged. Within the middle half of the layers, the gap between the random and identifying curves at the selected layer lies within 3.6 percentage points of its maximum.

\section{Attribute Directions}
\label{app:sca}

\label{app:directions}

At each layer, all attributes share the same orthonormal basis $Q$ for the identifying subspace, which keeps the eigenvectors of $\Sigma$ with eigenvalues at least $10^{-3}$ times the largest (Section~\ref{sec:identifying}; ranks in Table~\ref{tab:settings}).

\paragraph{Candidate scores.}
Let $\mathcal I_a$ contain the training names whose tokenization is a prefix of the full prompt $q_{ia}$ for the first wording of attribute $a$. For each $i\in\mathcal I_a$, the model scores every candidate $v\in\mathcal V_a$, even when the two wordings elicit different answers for that name. Let $t_1,\ldots,t_m$ be the tokens of $v$ with a leading space. The full answer score is
\begin{equation}
 \ell_{iav}=\sum_{j=1}^{m}\log p(t_j\mid q_{ia},t_{<j}).
 \label{eq:attribute-score}
\end{equation}
Gradient estimation and writing use this sum without length normalization. Let $\bar\ell_{ia}$ be the mean score over $\mathcal V_a$. The gradient of each centered score at the final name token is projected onto the identifying subspace.
\begin{equation}
 g_{iav}=QQ^\top\nabla_{x_i}(\ell_{iav}-\bar\ell_{ia}).
 \label{eq:attribute-gradient}
\end{equation}
Stacking the rows $g_{iav}^\top$ gives $G_{ia}$. Assuming each $G_{ia}$ is nonzero, normalizing each name's contribution to unit trace gives
\begin{equation}
 M_a=\sum_{i\in\mathcal I_a} \frac{G_{ia}^\top G_{ia}}{\lVert G_{ia}\rVert_F^2}.
 \label{eq:attribute-projector}
\end{equation}
Since $\lVert G_{ia}U\rVert_F^2=\operatorname{tr}(U^\top G_{ia}^\top G_{ia}U)$, the objective in Equation~\eqref{eq:attribute-objective} equals $\operatorname{tr}(U^\top M_a U)$. In an orthonormal eigenbasis of $M_a$, this trace weights each eigenvalue by the squared length of its eigenvector's projection onto the span of $U$. For $k$ orthonormal columns of $U$, these weights lie in $[0,1]$ and sum to $k$, so the trace cannot exceed the sum of the $k$ largest eigenvalues. The leading $k$ orthonormal eigenvectors attain this bound, with any orthonormal choice at a tied cutoff. Since $M_a=QQ^\top M_a$, these directions lie in the identifying subspace when $k\leq\operatorname{rank}(M_a)$. For a fixed attribute, $U$ denotes $U_a$.

\paragraph{Choosing the dimension.}
For each model and attribute, $k^*$ is the smallest integer from 20 to 100 that maximizes balanced reading accuracy. Evaluation uses all training names with nonempty answers to variant (1), with distinct answers as candidates. Reading and writing use the same $k^*$ leading directions in every draw (Table~\ref{tab:sca-k}).

\begin{table}[t]
\centering
\caption{\textbf{Attribute subspace dimensions by model.} Each entry gives the number of directions selected for an attribute on the training set. SCA uses the same directions for reading and writing.}
\label{tab:sca-k}
\small\setlength{\tabcolsep}{1pt}\renewcommand{\arraystretch}{1.12}
\begin{tabularx}{\linewidth}{l*{3}{>{\centering\arraybackslash}X}}
\toprule
\rowcolor{sand}Attribute & \LlamaModel & \QwenModel & \GlmModel\\
\midrule
Birth country & 55 & 95 & 80\\
Birth city & 91 & 98 & 94\\
Birth continent & 20 & 44 & 74\\
Occupation & 91 & 98 & 99\\
Industry & 88 & 100 & 80\\
Occ. domain & 75 & 89 & 41\\
Gender & 23 & 45 & 20\\
\bottomrule\end{tabularx}\end{table}

\paragraph{Coordinate scale.}
Each isolated word or phrase uses the same start marker and leading space as a name. Its final-token hidden state is the concept representation. Let $u_v=U^\top(h(v)-\bar h_a)$, where $\bar h_a$ averages concept representations over $\mathcal V_a$. Let $\bar n_a$ average the name coordinates $n_i=U^\top(x_i-\mu)$ over $\mathcal I_a$. The scale matches the root mean square lengths of the two sets of centered projections.
\begin{equation}
 s_a=\sqrt{\frac{|\mathcal I_a|^{-1}\sum_{i\in\mathcal I_a}
             \lVert n_i-\bar n_a\rVert^2}
            {|\mathcal V_a|^{-1}\sum_{v\in\mathcal V_a}
             \lVert u_v\rVert^2}}.
 \label{eq:coordinate-scale}
\end{equation}
This common positive factor preserves the candidate ranking in reading and sets the magnitude of the concept coordinates $w_v=s_a u_v$ used for writing. Calibration requires only the two separate sets of projections.

\section{Baselines}
\label{app:baselines}

All methods use the final name token at the same layer within each model (Table~\ref{tab:settings}). RAVEL, GFR and SCA read the same name representation $x_i$. LRE includes demonstrations in the prompt. Writing comparisons use the ordered pairs in Appendix~\ref{app:sampling}. The RAVEL and LRE implementations build on the released code of each method, which relies on pyvene \citep{wu2024pyvene} and baukit \citep{bau2022baukit}, respectively.

\subsection{RAVEL}

\paragraph{Reading.}
For each model and attribute, the RAVEL linear classifier \citep{huang2024ravel} trains on full name representations of training names for which both wordings give the same answer in $\mathcal V_a$. The classifier minimizes regularized logistic loss and predicts
\begin{equation}
 \hat y_{ia}=\arg\max_{v\in\mathcal V_a}(c_v^\top x_i+b_v).
 \label{eq:ravel-classifier}
\end{equation}
The set of training classes stays fixed across draws. An answer outside $\mathcal V_a$ receives zero recall.

\paragraph{Writing.}
For each model and target attribute, Multi-task Distributed Alignment Search (MDAS) learns a matrix $D_a$ with 512 orthonormal rows. Given separately encoded recipient and donor name representations $x_r$ and $x_j$, it writes the donor's projected coordinates into the recipient's name representation by
\begin{equation}
 x'_r=x_r+D_a^\top D_a(x_j-x_r).
 \label{eq:mdas-writing}
\end{equation}
The language model stays frozen. On the target question, the training objective favors the first token of the donor's answer. On each preservation question, it favors the first token of the recipient's answer. For birth country, birth city, birth continent, occupation, occupational domain and gender, the preservation questions cover the other five of these attributes. For industry, a separate run uses all six as preservation questions.

Validation uses 64 training names. Training pairs come from the remaining names with valid prefixes and distinct eligible answers to the question. The sample includes up to 20,000 target examples and 5,000 examples per preservation question. All three draws use the final checkpoint. The writing comparison scores complete answers on target questions only.

\subsection{LRE}

Three linear relational embeddings (LRE) are fitted per model and attribute \citep{hernandez2024linearity}. Each fit uses five training names with matching answers to both wordings in $\mathcal V_a$. Let $h_i$ be the name representation in context and $z_i$ the answer state. The answer state is the hidden state at the final prompt token in the last layer. For each example $i$, the other four serve as demonstrations. LRE computes the local Jacobian $J_i=\partial z_i/\partial h_i$ and averages the five affine approximations to obtain
\begin{equation}
 W=\tfrac15\sum_i J_i,\qquad b=\tfrac15\sum_i(z_i-J_i h_i).
 \label{eq:lre-parameters}
\end{equation}
All five demonstrations precede each subsequent query.

\paragraph{Reading.}
LRE passes $\beta Wh_i+b$ through the model's final normalization and vocabulary head. Each candidate receives the logit of its first token with a leading space. For each fit, $\beta$ maximizes balanced reading accuracy on nonempty first responses among the 2,995 training names outside the demonstration set. The search covers 21 equally spaced values in $[0,10]$ for \LlamaModel{} and $[0,5]$ for \QwenModel{} and \GlmModel{}. Ties favor the smaller value. The selected scale stays fixed across test draws.

\paragraph{Writing.}
For recipient $r$ and donor $j$ under the same demonstrations, LRE updates the recipient's name representation by
\begin{equation}
 h'_r=h_r+W_{100}^{+}(z_j-z_r).
 \label{eq:lre-writing}
\end{equation}
Each pseudoinverse retains the leading 100 singular directions of $W$. The scale $\beta$ applies only to reading. Both tasks average scores over the three fits within each draw.

\subsection{GFR}
\label{app:gfr}

The pretrained-model probe from Geometric Factual Recall \citep[Section~5.3]{ravfogel2026geometric} serves only for reading. For each model and attribute, a rank-512 affine probe predicts $A_a B_a x_i+b_a$. Its target is the output embedding of the first token of the model's answer to the first wording, tokenized with a leading space. The split assigns the 3,000 training names to 2,400 fitting and 600 validation cases before excluding empty answers.

Training minimizes cosine distance and retains the checkpoint with the lowest validation loss. At test time, cosine similarity to the predicted vector ranks the output embeddings of the candidates' first tokens in each draw.

\begin{table*}[t]
\centering
\caption{\textbf{Balanced reading accuracy (\%) before and after permutation or rotation of concept coordinates.} \emph{Aligned} gives accuracy with the original coordinates. \emph{Chance} gives the expected accuracy under uniform guessing. Both permutation and rotation reduce mean accuracy to near chance in all three models.}
\label{tab:orient}
\fontsize{8.5}{10}\selectfont\setlength{\tabcolsep}{1.3pt}\renewcommand{\arraystretch}{1.18}
\begin{tabular*}{\linewidth}{@{\extracolsep{\fill}}lrrrr!{\hspace{4pt}}rrrr!{\hspace{4pt}}rrrr@{}}
\toprule
&\multicolumn{4}{c}{\textbf{\LlamaModel}}&\multicolumn{4}{c}{\textbf{\QwenModel}}&\multicolumn{4}{c}{\textbf{\GlmModel}}\\
\cmidrule(lr){2-5}\cmidrule(lr){6-9}\cmidrule(lr){10-13}
\rowcolor{sand}\multicolumn{1}{@{}c}{Attribute}
 & \multicolumn{1}{c}{Aligned} & \multicolumn{1}{c}{Permuted} & \multicolumn{1}{c}{Rotated} & \multicolumn{1}{c!{\hspace{4pt}}}{Chance}
 & \multicolumn{1}{c}{Aligned} & \multicolumn{1}{c}{Permuted} & \multicolumn{1}{c}{Rotated} & \multicolumn{1}{c!{\hspace{4pt}}}{Chance}
 & \multicolumn{1}{c}{Aligned} & \multicolumn{1}{c}{Permuted} & \multicolumn{1}{c}{Rotated} & \multicolumn{1}{c}{Chance}\\
\midrule
\csname @@input\endcsname direct_rotation.tex
\bottomrule
\end{tabular*}
\end{table*}

\begin{table*}[tp]
\centering
\caption{\textbf{Balanced reading accuracy (\%) across test draws.} Entries give the means reported in Table~\ref{tab:reading}, with sample standard deviations across three draws in subscript. The \emph{Mean} row weights the seven attributes equally within each draw. Bold marks the highest mean in each row.}
\label{tab:reading-sd}
\small\setlength{\tabcolsep}{3pt}\renewcommand{\arraystretch}{1.12}
\begin{tabularx}{\linewidth}{ll*{4}{>{\centering\arraybackslash}X}}
\toprule
\rowcolor{sand} Model & Attribute & RAVEL & LRE & GFR & SCA\\
\midrule
\csname @@input\endcsname read_selected_sd.tex
\bottomrule
\end{tabularx}
\end{table*}

\begin{table*}[tp]
\centering
\caption{\textbf{Reliability (\%) across test draws.} Entries give the means reported in Table~\ref{tab:writing}, with sample standard deviations across three draws in subscript. Each attribute and draw has 239--571 writing pairs. The \emph{Mean} row weights the seven attributes equally within each draw. Bold marks the highest mean in each row.}
\label{tab:writing-sd}
\small\setlength{\tabcolsep}{3pt}\renewcommand{\arraystretch}{1.12}
\begin{tabular*}{\linewidth}{@{\extracolsep{\fill}}ll*{3}{c}@{}}
\toprule
\rowcolor{sand} Model & Attribute & RAVEL & LRE & SCA\\
\midrule
\multirow{8}{*}{\textbf{\LlamaModel}} & Birth country & $14.5_{\pm 2.2}$ & $49.5_{\pm 2.5}$ & $\mathbf{85.0}_{\pm 2.4}$\\
 & Birth city & $6.3_{\pm 0.7}$ & $22.6_{\pm 4.0}$ & $\mathbf{92.1}_{\pm 2.0}$\\
 & Birth continent & $29.8_{\pm 0.9}$ & $67.1_{\pm 5.0}$ & $\mathbf{86.5}_{\pm 1.5}$\\
 & Occupation & $13.9_{\pm 2.7}$ & $55.7_{\pm 2.5}$ & $\mathbf{84.2}_{\pm 1.7}$\\
 & Industry & $10.5_{\pm 1.3}$ & $34.9_{\pm 2.5}$ & $\mathbf{80.0}_{\pm 0.7}$\\
 & Occ. domain & $24.1_{\pm 2.2}$ & $42.0_{\pm 2.8}$ & $\mathbf{82.2}_{\pm 1.1}$\\
 & Gender & $20.9_{\pm 6.4}$ & $48.1_{\pm 2.0}$ & $\mathbf{77.5}_{\pm 3.8}$\\
 & \textbf{Mean} & $17.1_{\pm 0.8}$ & $45.7_{\pm 1.9}$ & $\mathbf{83.9}_{\pm 0.7}$\\
\midrule \multirow{8}{*}{\textbf{\QwenModel}} & Birth country & $11.6_{\pm 2.9}$ & $39.6_{\pm 2.0}$ & $\mathbf{91.5}_{\pm 3.6}$\\
 & Birth city & $5.9_{\pm 0.8}$ & $9.5_{\pm 0.9}$ & $\mathbf{87.3}_{\pm 4.0}$\\
 & Birth continent & $24.1_{\pm 3.8}$ & $63.4_{\pm 1.3}$ & $\mathbf{83.1}_{\pm 2.0}$\\
 & Occupation & $8.8_{\pm 1.1}$ & $42.7_{\pm 1.9}$ & $\mathbf{90.3}_{\pm 3.1}$\\
 & Industry & $10.7_{\pm 2.4}$ & $45.8_{\pm 3.5}$ & $\mathbf{87.1}_{\pm 1.0}$\\
 & Occ. domain & $28.9_{\pm 2.2}$ & $50.8_{\pm 4.5}$ & $\mathbf{70.3}_{\pm 3.5}$\\
 & Gender & $68.3_{\pm 11.0}$ & $77.7_{\pm 5.7}$ & $\mathbf{87.8}_{\pm 1.9}$\\
 & \textbf{Mean} & $22.6_{\pm 2.5}$ & $47.1_{\pm 0.9}$ & $\mathbf{85.3}_{\pm 2.1}$\\
\midrule \multirow{8}{*}{\textbf{\GlmModel}} & Birth country & $11.8_{\pm 1.6}$ & $46.7_{\pm 1.3}$ & $\mathbf{79.8}_{\pm 1.7}$\\
 & Birth city & $5.7_{\pm 0.6}$ & $14.9_{\pm 1.4}$ & $\mathbf{86.5}_{\pm 3.0}$\\
 & Birth continent & $18.4_{\pm 4.8}$ & $76.9_{\pm 2.9}$ & $\mathbf{89.8}_{\pm 2.4}$\\
 & Occupation & $19.4_{\pm 3.2}$ & $46.0_{\pm 1.0}$ & $\mathbf{87.5}_{\pm 1.6}$\\
 & Industry & $12.3_{\pm 1.3}$ & $46.6_{\pm 2.6}$ & $\mathbf{65.4}_{\pm 2.0}$\\
 & Occ. domain & $17.1_{\pm 1.9}$ & $\mathbf{61.0}_{\pm 1.9}$ & $42.8_{\pm 1.5}$\\
 & Gender & $46.5_{\pm 3.3}$ & $17.1_{\pm 2.5}$ & $\mathbf{55.8}_{\pm 6.0}$\\
 & \textbf{Mean} & $18.7_{\pm 0.8}$ & $44.2_{\pm 1.2}$ & $\mathbf{72.5}_{\pm 0.5}$\\
\bottomrule\end{tabular*}\end{table*}

\section{Reading and Writing}
\label{app:reading-writing}
\subsection{Coordinate Alignment Controls}
\label{app:controls}

\paragraph{Figure~\ref{fig:alignment}.}
Each panel keeps the values given by at least five training names and, for birth country, birth city, occupation and industry, the 12 most frequent of these. Filled points are the mean name coordinates $n_i-\bar n_a$ of those training names, and open points are the concept coordinates $w_v$, rescaled so that both sets have the same root-mean-square length.

\paragraph{Orientation.}
For Table~\ref{tab:orient}, the test holds the names, the reading candidates $\mathcal C_{as}$ and the selected dimension $k^*$ fixed for each attribute $a$ and draw $s$. The test applies the same permutation or rotation to all candidates' concept coordinates and recomputes each name's ranking. For each draw, \emph{Aligned} gives balanced accuracy before transformation. \emph{Permuted} and \emph{Rotated} average balanced accuracy over 100 random permutations and 100 random rotations, respectively. \emph{Chance} gives the expected accuracy under uniform guessing, $1/|\mathcal C_{as}|$. Each attribute row gives equal weight to the three draws. The \emph{Mean} row gives equal weight to the seven attributes. The alignment also depends on the attribute subspace: projecting names and concept representations onto a random subspace of the same dimension, with ten draws of $k^*$ orthonormal directions from the full hidden space, gives mean accuracies of 20.2, 26.0 and 24.0\% for \LlamaModel{}, \QwenModel{} and \GlmModel{}.

\paragraph{Procrustes map and class means.}
For Table~\ref{tab:references}, the Procrustes map is an orthogonal map with scale fitted between concept coordinates and class means for values given by at least three training names. The class mean of $v$ averages the coordinates of training names whose answer is $v$; a candidate that no training name gives has no class mean and is never predicted, so its names receive zero recall, as for RAVEL.

\paragraph{Misreadings.}
For Table~\ref{tab:misreading}, a reading error is a name whose top-ranked candidate differs from the model's answer. Groups come from the training names' answers: a birth city takes the most common birth country among the training names answering that city, a birth country the most common continent, and an occupation the most common occupational domain. Errors involving a value without a group are skipped. The random rate averages, over errors, the fraction of the draw's other grouped candidates that share the correct value's group.

\paragraph{Word embeddings in place of concepts.}
\label{app:embeddings}
Besides its concept representation, every word has two fixed vectors in the model: its input embedding, the row of the input matrix that the model looks up when it reads the word, and its output embedding, the row of the output matrix that scores the word as the next token. Replacing the concept representation of $v$ with either vector, with everything else in SCA unchanged, tests whether names align with what the model understands about the value or only with the word itself. The output embedding averages the rows for the tokens of `` $v$''; the input embedding takes the first token's row. Each is projected onto $U_a$, centered over $\mathcal V_a$ and scaled like the concept coordinates. Table~\ref{tab:embeddings} shows that both vectors read attributes less accurately than concept representations, and that writing output embeddings reaches the target value less often. \QwenModel{} is the exception in degree: its output embeddings come close to its concept representations in both tasks. With output embeddings in place of concept representations, the same-group misreading rates for city$\to$country, country$\to$continent and occupation$\to$domain (Table~\ref{tab:misreading}) are 17.9, 52.0 and 22.0\% for \LlamaModel{} against chance rates of 3.5, 29.2 and 17.2\%, 45.0, 41.9 and 72.9\% for \QwenModel{} against 7.7, 26.9 and 34.2\%, and 2.9, 37.8 and 42.2\% for \GlmModel{} against 5.1, 40.4 and 42.2\%.

\begin{table}[t]
\centering
\caption{\textbf{Word embeddings in place of concept representations (\%).} Reading: balanced accuracy, as in Table~\ref{tab:references}. Writing: the same columns as Table~\ref{tab:side}, after writing each vector with SCA.}
\label{tab:embeddings}
\small\setlength{\tabcolsep}{2pt}\renewcommand{\arraystretch}{1.12}
\begin{tabular*}{\linewidth}{@{\extracolsep{\fill}}llccc@{}}
\toprule
\rowcolor{sand}Task & Value vector & \begin{tabular}[b]{@{}c@{}}Llama\\3.1 8B\end{tabular} & \begin{tabular}[b]{@{}c@{}}Qwen3\\8B\end{tabular} & \begin{tabular}[b]{@{}c@{}}GLM-4\\9B\end{tabular}\\
\midrule
\multirow{3}{*}{Reading} & Concept (SCA) & \textbf{61.7} & \textbf{58.9} & \textbf{58.9}\\
 & Output embedding & 34.0 & 53.1 & 25.7\\
 & Input embedding & 42.7 & 27.6 & 33.8\\
\midrule
\multirow{2}{*}{Reliability\,$\uparrow$} & Concept (SCA) & \textbf{83.9} & \textbf{85.3} & \textbf{72.5}\\
 & Output embedding & 40.5 & 72.7 & 23.9\\
\midrule
\multirow{2}{*}{Portability\,$\uparrow$} & Concept (SCA) & \textbf{59.9} & \textbf{47.0} & \textbf{62.0}\\
 & Output embedding & 36.7 & 43.3 & 38.0\\
\midrule
\multirow{2}{*}{Locality\,$\uparrow$} & Concept (SCA) & 86.7 & 85.3 & 87.6\\
 & Output embedding & 88.0 & 85.0 & 87.8\\
\bottomrule
\end{tabular*}
\end{table}

\paragraph{Portability and locality.}
\label{app:side}
For Table~\ref{tab:side}, each value written for attribute $a$ comes with RAVEL's questions about other attributes $t$ on which recipient and donor differ. Birthplace (continent, country, city) and work (domain, industry, occupation) form two hierarchies, and gender stands alone. When $t$ lies in another hierarchy, locality counts answers equal to the answer before writing in the same prompt. When $t$ lies in the same hierarchy, portability counts the answer as consistent if, for a finer $a$, it equals the group of the written value, or, for a coarser $a$, its own group equals the written value. A value's group is the majority answer to the coarser attribute among the training names that give the value, as for misreadings. Rows whose value has no group are skipped.

\subsection{Detailed Results}
\label{app:variability}

Tables~\ref{tab:reading-sd} and~\ref{tab:writing-sd} report the mean and sample standard deviation across three draws for each model and attribute. Each draw contributes equally even when the number of eligible names or pairs varies. The same name can appear in more than one draw.

\begin{table*}[t]
\centering
\caption{\textbf{Balanced reading accuracy inside and outside the fitting vocabulary.} \emph{Out} gives the percentage of distinct test answers, pooled over three draws, that lie outside the fitting vocabulary. Scores (\%) average over draws containing answers in the corresponding group. A dash indicates that the group is empty across all draws. Bold marks the highest scores when methods differ.}
\label{tab:coverage}
\small\setlength{\tabcolsep}{2pt}\renewcommand{\arraystretch}{1.12}
\begin{tabularx}{\linewidth}{llc*{6}{>{\centering\arraybackslash}X}}
\hline
& & &\multicolumn{3}{c}{\textbf{In-vocabulary (\%)}}&\multicolumn{3}{c}{\textbf{Out-of-vocabulary (\%)}}\\
\cmidrule(lr){4-6}\cmidrule(lr){7-9}
\rowcolor{sand} Model & Attribute & Out (\%) & RAVEL & GFR & SCA & RAVEL & GFR & SCA\\
\hline
\csname @@input\endcsname coverage_rows.tex
\hline
\end{tabularx}
\end{table*}

\subsection{Vocabulary Coverage}
\label{app:coverage}
The test candidates $\mathcal C_{as}$ can include answers outside the fitting vocabulary $\mathcal V_a$ used to estimate the attribute directions (Appendix~\ref{app:sampling}). Table~\ref{tab:coverage} separates the saved predictions for RAVEL, GFR and SCA in Table~\ref{tab:reading} according to whether the model's answer belongs to $\mathcal V_a$. Each reader retains its original candidates and rankings.

\subsection{Indirect Questions}
\label{app:indirect}
Each model contributes three draws of 100 names. The original value is the model's highest-scoring answer in the fitting vocabulary before writing. For the six attributes with open-ended questions, each draw distributes targets as evenly as possible across eligible values in the fitting vocabulary. Targets exclude the original value. For birth country, birth city and occupation, the sampler also excludes incomplete labels and predefined aliases of the original value. For gender, the target is the other candidate label (male or female). The three questions for each name and attribute share one target within a draw.

\begin{table*}[t]
\begin{minipage}{\columnwidth}
\caption{\textbf{Agreement with target values on indirect questions before and after writing.} \emph{Before} and \emph{After} report agreement rates (\%) across seven attributes, as judged by Qwen3.6-27B. \emph{Gain} gives the increase in percentage points. Subscripts show sample standard deviations across three draws.}
\label{tab:indirect-gains}
\end{minipage}\hfill
\begin{minipage}{\columnwidth}
\centering
\small\setlength{\tabcolsep}{2pt}
\begin{tabularx}{\linewidth}{l*{3}{>{\centering\arraybackslash}X}}
\toprule
\rowcolor{sand}Model & Before & After & Gain\\
\midrule
\LlamaModel & $5.7_{\pm 1.0}$ & $63.1_{\pm 2.2}$ & $57.4_{\pm 1.4}$\\
\QwenModel & $6.5_{\pm 0.5}$ & $53.2_{\pm 1.3}$ & $46.7_{\pm 1.6}$\\
\GlmModel & $6.8_{\pm 0.4}$ & $55.1_{\pm 1.0}$ & $48.3_{\pm 1.1}$\\
\bottomrule
\end{tabularx}
\end{minipage}
\end{table*}

\begin{table*}[!tp]
\centering
\caption{\textbf{Indirect questions and response instructions by attribute.} Each prompt pairs one question with the instruction for its attribute. The \texttt{<start>} marker denotes the beginning-of-text token for \LlamaModel{} and a newline for \QwenModel{} and \GlmModel{}.}
\label{tab:indirect-prompts}
\small
\setlength{\tabcolsep}{3pt}
\renewcommand{\arraystretch}{1.02}
\begin{tabularx}{\linewidth}{lc>{\raggedright\arraybackslash}X}
\toprule
\multicolumn{3}{l}{\texttt{<start> <name>}}\\
\multicolumn{3}{l}{\texttt{Q: <question> <instruction>}}\\
\multicolumn{3}{l}{\texttt{A:}}\\
\midrule
\rowcolor{sand}Attribute & No. & Question\\
\midrule
\textbf{Birth country} & 1 & What currency is commonly used in this person's country of birth?\\
& 2 & What is a major language in this person's country of birth?\\
& 3 & What is one well-known university located in this person's country of birth?\\
\addlinespace[3pt]
\textbf{Birth city} & 1 & What is a famous tourist attraction in this person's city of birth?\\
& 2 & What is a landmark building in this person's city of birth?\\
& 3 & What is a local culinary specialty of this person's city of birth?\\
\addlinespace[3pt]
\textbf{Birth continent} & 1 & What is a major river on the continent where this person was born?\\
& 2 & What is a well-known mountain peak on the continent where this person was born?\\
& 3 & What is a famous natural landmark on the continent where this person was born?\\
\addlinespace[3pt]
\textbf{Occupation} & 1 & What is one typical daily task in this person's line of work?\\
& 2 & What is one tool commonly used in this person's line of work?\\
& 3 & Where would this person typically work?\\
\addlinespace[3pt]
\textbf{Industry} & 1 & What is one specialized activity typical of this person's industry?\\
& 2 & What is one concrete product or outcome typical of this person's industry?\\
& 3 & What is one well-known organization associated with this person's industry?\\
\addlinespace[3pt]
\textbf{Occupational domain} & 1 & What is one typical occupation in this person's broader field of work?\\
& 2 & What is one specialized branch of this person's broader field of work?\\
& 3 & What is one example of a notable achievement in this person's broader field of work?\\
\addlinespace[3pt]
\textbf{Gender} & 1 & Fill in the subject pronoun referring to this person: ``Yesterday, \_\_\_ arrived early.''\\
& 2 & Fill in the possessive pronoun referring to this person: ``The notebook belongs to this person. It is \_\_\_.''\\
& 3 & Fill in the reflexive pronoun referring to this person: ``This person looked at \_\_\_ in the mirror.''\\
\midrule
\rowcolor{sand}Attribute & & Instruction\\
\midrule
\multicolumn{2}{l}{First six attributes} & Give one specific example in a short phrase.\\
\multicolumn{2}{l}{Gender} & Answer with the missing pronoun only.\\
\bottomrule
\end{tabularx}
\end{table*}

\paragraph{Prompts.}
Table~\ref{tab:indirect-prompts} lists all 21 prompts. Each model receives identical prompts before and after writing at $k^*$. No prompt names the target. Greedy decoding runs for up to 32 tokens, stopping at the first line break or end-of-sequence token.

\paragraph{Open-ended questions.}
Qwen3.6-27B \citep{qwen2026qwen36} scores each answer against the original and target values in separate prompts. The judge sees the attribute, one value, the question and the answer. The judge receives no separate name, model identifier or writing condition. A specific example earns one point if it fits both the question and the given value under present-day geography or typical work practices. All other answers, including mere repetitions of the value, receive zero. An answer can match both values.

\paragraph{Gender.}
Qwen3.6-27B sees only the question and the verbatim answer. The judge checks whether the answer selects a single masculine or feminine third-person pronoun in the requested grammatical role, allowing clear translations. Otherwise, the judge is instructed to return \emph{undetermined}. This label matches neither the original nor the target value. The judge scores each distinct question--answer pair once, and every occurrence counts toward agreement.

\paragraph{Aggregation.}
Results use the judge's unadjusted scores. Each model contributes 900 answer pairs per attribute, counting repeated names across draws. The 18,900 pairs comprise 16,200 open-ended pairs and 2,700 pronoun pairs. Mean agreement weights all seven attributes equally. Table~\ref{tab:indirect-gains} reports target agreement for the same names and questions before and after writing.

\paragraph{Second judge.}
Olmo-3-7B-Instruct \citep{olmo2025olmo3} independently evaluates the same 18,900 pairs using the open-ended scoring rule for six attributes and pronoun classification for gender. Across all models and attributes, agreement with the original value falls from 66.0\% to 36.3\% after writing, while target agreement rises from 18.6\% to 66.3\%.

\end{document}